\documentclass[conf]{new-aiaa}
\usepackage[utf8]{inputenc}

\usepackage{xcolor}

\usepackage{graphicx, float}
\usepackage{amsmath}
\usepackage[version=4]{mhchem}
\usepackage{siunitx}
\usepackage{longtable,tabularx}
\newsavebox{\tabbox}
\usepackage{xcolor}
\usepackage{tikz}
\usetikzlibrary{arrows.meta, positioning, fit, backgrounds, calc}

\definecolor{PreFlight}{HTML}{2F3A4A}
\definecolor{OrbitBlue}{HTML}{1F77B4}
\definecolor{PromptPurple}{HTML}{7B3FA1}
\definecolor{MaskGreen}{HTML}{2E8B57}
\definecolor{MetricOrange}{HTML}{C46A1A}
\definecolor{SoftGray}{HTML}{F4F6F8}
\newcommand{\nEdgeFrozenMidEnc}{1253}
\newcommand{\nEdgeFrozenMidFrame}{1.99}
\newcommand{\nEdgeFrozenMidEnergy}{21.6}
\newcommand{\nEdgeFrozenMidPeak}{1174}
\newcommand{\nEdgeFrozenMidParams}{486.9}
\newcommand{\nEdgeFrozenMidAPClean}{0.352}
\newcommand{\nEdgeFrozenMidAPDarkNinety}{0.208}
\newcommand{\nEdgeFrozenFullEnc}{3050}
\newcommand{\nEdgeFrozenFullFrame}{4.80}
\newcommand{\nEdgeFrozenFullEnergy}{51.2}
\newcommand{\nEdgeFrozenFullPeak}{1307}
\newcommand{\nEdgeFrozenFullParams}{486.9}
\newcommand{\nEdgeFrozenFullAPClean}{0.363}
\newcommand{\nEdgeFrozenFullAPDarkNinety}{0.237}
\newcommand{\nEdgeAdaptedMidAPClean}{0.349}
\newcommand{\nEdgeAdaptedMidAPDarkNinety}{0.260}
\newcommand{\nEdgeAdaptedFullAPClean}{0.365}
\newcommand{\nEdgeAdaptedFullAPDarkNinety}{0.289}
\newcommand{\nEdgePrunedMidEnc}{1128}
\newcommand{\nEdgePrunedMidFrame}{1.87}
\newcommand{\nEdgePrunedMidEnergy}{20.1}
\newcommand{\nEdgePrunedMidPeak}{987}
\newcommand{\nEdgePrunedMidParams}{394.6}
\newcommand{\nEdgePrunedMidAPClean}{0.358}
\newcommand{\nEdgePrunedMidAPDarkNinety}{0.267}
\newcommand{\nEdgePrunedFullEnc}{2682}
\newcommand{\nEdgePrunedFullFrame}{4.35}
\newcommand{\nEdgePrunedFullEnergy}{46.9}
\newcommand{\nEdgePrunedFullPeak}{1131}
\newcommand{\nEdgePrunedFullParams}{394.6}
\newcommand{\nEdgePrunedFullAPClean}{0.377}
\newcommand{\nEdgePrunedFullAPDarkNinety}{0.292}
\newcommand{\nConfFrozenTZero}{0.390}
\newcommand{\nConfFrozenTSixty}{0.277}
\newcommand{\nConfFrozenTNinety}{0.231}
\newcommand{\nConfFrozenPThirty}{0.216}
\newcommand{\nConfFrozenPSixty}{0.191}
\newcommand{\nConfFrozenPNinety}{0.146}
\newcommand{\nConfAdaptedTZero}{0.392}
\newcommand{\nConfAdaptedTSixty}{0.325}
\newcommand{\nConfAdaptedTNinety}{0.301}
\newcommand{\nConfAdaptedPThirty}{0.248}
\newcommand{\nConfAdaptedPSixty}{0.220}
\newcommand{\nConfAdaptedPNinety}{0.179}
\newcommand{\nConfGainTSixty}{$+$0.046}
\newcommand{\nConfGainTSixtyCI}{[$+$0.025, $+$0.067]}
\newcommand{\nConfGainTNinety}{$+$0.068}
\newcommand{\nConfGainTNinetyCI}{[$+$0.044, $+$0.093]}
\newcommand{\nConfPhaseGainSixty}{$-$0.003}
\newcommand{\nConfPhaseGainSixtyCI}{[$-$0.011, $+$0.013]}
\newcommand{\nConfPhaseGainNinety}{0.000}
\newcommand{\nConfPhaseGainNinetyCI}{[$-$0.010, $+$0.020]}
\newcommand{\nEdgeYoloNanoEnergy}{0.52}
\newcommand{\nEdgeYoloNanoPeak}{144}
\newcommand{\nEdgeYoloNanoParams}{2.9}
\newcommand{\nEdgeYoloNanoAP}{0.459}
\newcommand{\nEdgeYoloSmallEnergy}{0.64}
\newcommand{\nEdgeYoloSmallPeak}{147}
\newcommand{\nEdgeYoloSmallParams}{10.1}
\newcommand{\nEdgeYoloSmallAP}{0.468}
\newcommand{\nEdgeYoloWideEnergy}{0.82}
\newcommand{\nEdgeYoloWidePeak}{141}
\newcommand{\nEdgeYoloWideParams}{2.9}
\newcommand{\nEdgeYoloWideAP}{0.468}
\newcommand{\nEdgeYoloNanoFrameS}{0.057}
\newcommand{\nEdgeYoloSmallFrameS}{0.068}
\newcommand{\nEdgeYoloWideFrameS}{0.089}
\newcommand{\nTestPublishedAP}{0.385}
\newcommand{\nTestPublishedAPStrict}{0.267}
\newcommand{\nTestPublishedBody}{0.639}
\newcommand{\nTestPublishedSolar}{0.598}
\newcommand{\nTestPublishedAntenna}{0.221}
\newcommand{\nTestPublishedThruster}{0.081}
\newcommand{\nTestPublishedSmall}{0.151}
\newcommand{\nTestStructuredAP}{0.390}
\newcommand{\nTestStructuredAPStrict}{0.272}
\newcommand{\nTestStructuredBody}{0.640}
\newcommand{\nTestStructuredSolar}{0.608}
\newcommand{\nTestStructuredAntenna}{0.226}
\newcommand{\nTestStructuredThruster}{0.086}
\newcommand{\nTestStructuredSmall}{0.156}
\newcommand{\nTestNamesAP}{0.313}
\newcommand{\nTestNamesAPStrict}{0.221}
\newcommand{\nTestNamesBody}{0.555}
\newcommand{\nTestNamesSolar}{0.612}
\newcommand{\nTestNamesAntenna}{0.083}
\newcommand{\nTestNamesThruster}{0.001}
\newcommand{\nTestNamesSmall}{0.042}
\newcommand{\nTestYoloNanoAP}{0.445}
\newcommand{\nTestYoloNanoAPStrict}{0.294}
\newcommand{\nTestYoloNanoBody}{0.762}
\newcommand{\nTestYoloNanoSolar}{0.768}
\newcommand{\nTestYoloNanoAntenna}{0.194}
\newcommand{\nTestYoloNanoThruster}{0.054}
\newcommand{\nTestYoloNanoSmall}{0.124}
\newcommand{\nTestYoloSmallAP}{0.443}
\newcommand{\nTestYoloSmallAPStrict}{0.295}
\newcommand{\nTestYoloSmallBody}{0.717}
\newcommand{\nTestYoloSmallSolar}{0.782}
\newcommand{\nTestYoloSmallAntenna}{0.182}
\newcommand{\nTestYoloSmallThruster}{0.092}
\newcommand{\nTestYoloSmallSmall}{0.137}
\newcommand{\nTestYoloMediumAP}{0.445}
\newcommand{\nTestYoloMediumAPStrict}{0.299}
\newcommand{\nTestYoloMediumBody}{0.746}
\newcommand{\nTestYoloMediumSolar}{0.778}
\newcommand{\nTestYoloMediumAntenna}{0.184}
\newcommand{\nTestYoloMediumThruster}{0.071}
\newcommand{\nTestYoloMediumSmall}{0.127}
\newcommand{\nTestYoloLargeAP}{0.459}
\newcommand{\nTestYoloLargeAPStrict}{0.307}
\newcommand{\nTestYoloLargeBody}{0.731}
\newcommand{\nTestYoloLargeSolar}{0.805}
\newcommand{\nTestYoloLargeAntenna}{0.189}
\newcommand{\nTestYoloLargeThruster}{0.112}
\newcommand{\nTestYoloLargeSmall}{0.150}
\newcommand{\nTestYoloHugeAP}{0.461}
\newcommand{\nTestYoloHugeAPStrict}{0.309}
\newcommand{\nTestYoloHugeBody}{0.745}
\newcommand{\nTestYoloHugeSolar}{0.786}
\newcommand{\nTestYoloHugeAntenna}{0.219}
\newcommand{\nTestYoloHugeThruster}{0.093}
\newcommand{\nTestYoloHugeSmall}{0.156}
\newcommand{\nTestImages}{129}
\newcommand{\nTestInstances}{871}
\newcommand{\nGbFrozenFullSpeed}{11.7}
\newcommand{\nGbFrozenFullEnc}{293}
\newcommand{\nGbFrozenFullFrameMs}{410}
\newcommand{\nGbFrozenFullFrame}{0.41}
\newcommand{\nGbFrozenFullFps}{2.4}
\newcommand{\nGbFrozenFullEnergy}{29.0}
\newcommand{\nGbFrozenFullPower}{70.6}
\newcommand{\nGbFrozenFullPeak}{2873}
\newcommand{\nGbFrozenMidSpeed}{11.5}
\newcommand{\nGbFrozenMidEnc}{111}
\newcommand{\nGbFrozenMidFrameMs}{173}
\newcommand{\nGbFrozenMidFrame}{0.17}
\newcommand{\nGbFrozenMidFps}{5.8}
\newcommand{\nGbFrozenMidEnergy}{11.5}
\newcommand{\nGbFrozenMidPower}{66.1}
\newcommand{\nGbFrozenMidPeak}{2623}
\newcommand{\nGbPrunedFullSpeed}{14.7}
\newcommand{\nGbPrunedFullEnc}{179}
\newcommand{\nGbPrunedFullFrameMs}{296}

\newcommand{\nGbPrunedFullFps}{3.4}
\newcommand{\nGbPrunedFullEnergy}{17.2}
\newcommand{\nGbPrunedFullPower}{57.9}
\newcommand{\nGbPrunedFullPeak}{2731}
\newcommand{\nGbPrunedMidSpeed}{14.5}
\newcommand{\nGbPrunedMidEnc}{68}
\newcommand{\nGbPrunedMidFrameMs}{129}

\newcommand{\nGbPrunedMidFps}{7.8}
\newcommand{\nGbPrunedMidEnergy}{6.9}
\newcommand{\nGbPrunedMidPower}{52.5}
\newcommand{\nGbPrunedMidPeak}{2275}
\newcommand{\nGbYoloSpeed}{9.9}
\newcommand{\nGbYoloFrameMs}{5.8}

\newcommand{\nGbYoloFps}{174}
\newcommand{\nGbYoloEnergy}{0.11}
\newcommand{\nGbYoloPower}{19.0}
\newcommand{\nGbYoloPeak}{153}

\newcommand{\nGbEncSaveFull}{39}
\newcommand{\nGbBridgeTotal}{37}

\newcommand{\nGbYoloGapFrozenBoard}{84}
\newcommand{\nGbYoloGapBoard}{33}
\newcommand{\nGbCosMin}{0.9998}

\title{Frozen Vision–Language Models for Low-SWaP Spacecraft Inspection}

\author{
Nicholas A. Welsh\footnote{Undergraduate Researcher, Department of Mathematics and Systems Engineering, AIAA Student Member.},
Lennon J. Shikhman\footnote{Graduate Researcher, Department of Mathematics and Systems Engineering, AIAA Student Member.},
and Ryan T. White\footnote{Associate Professor, Department of Mathematics and Systems Engineering, AIAA Member.}}

\affil{College of Engineering and Science, Florida Institute of Technology, Melbourne, FL, 32901}

\begin{document}

\maketitle

\begin{abstract}
Vision--language models let text prompts specify new spacecraft inspection targets after launch but strain tight onboard size, weight, and power budgets. This work evaluates the Segment Anything Model 3 (SAM3) for prompt-driven segmentation of spacecraft bodies, solar arrays, antennas, and thrusters. With text prompts and fixed weights, SAM3 reaches a test average precision (AP) of 0.390 at 1008~px, 0.055 below a supervised YOLO11n. Label-free encoder adaptation before launch leaves clean accuracy unchanged and, in a confirmatory test, reduces the AP lost to simulated shadow by 0.046 and 0.068 at two levels, on bodies and solar arrays only, with shadow from the training simulator. In exploratory runs, pruning 30\% of the encoder's multilayer perceptron channels makes it about 10\% faster on the edge board without measurable accuracy loss, and weight-only INT8 quantization nearly halves the weights but slows the encoder. On an emulated 10 W Jetson Orin Nano 4GB, frozen SAM3 takes 1.99 s per frame at 672 px and 4.80 s at 1008 px, against \nGbFrozenMidFrame~s and \nGbFrozenFullFrame~s on a Dell Pro Max with GB10. Promptable models suit flexible post-launch targeting, fixed detectors stay cheaper for recurring tasks, and larger edge hardware brings onboard use closer.
\end{abstract}

\section{Nomenclature}

{\renewcommand\arraystretch{1.0}
\noindent\begin{longtable*}{@{}l @{\quad=\quad} l@{}}
$AP$ & average precision \\
$AP@0.50$ & average precision at IoU threshold 0.50 \\
$AP@0.50{:}0.95$ & average precision averaged over IoU thresholds from 0.50 to 0.95 \\
$IoU$ & intersection over union \\
$mAP$ & mean average precision \\
dark60, dark90 & WSD validation split with simulated 60 and 90 degree shadow \\
drop & clean AP minus shadowed AP \\
drop gain & drop of the frozen model minus drop of the evaluated model \\
P30, P60, P90 & rendered Sun phase sets at 30, 60, and 90 degrees \\
$r$ & LoRA rank \\
T0, T60, T90 & WSD test split, clean and with simulated 60 and 90 degree shadow \\
bfloat16 & 16-bit brain floating-point format \\
FP16, FP32 & 16-bit and 32-bit floating-point formats \\
FPN & feature pyramid network \\
INT8 & 8-bit integer quantization format \\
LoRA & low-rank adaptation \\
MLP & multilayer perceptron \\
SAM & Segment Anything Model \\
SAM3 & Segment Anything Model 3 \\
SWaP & size, weight, and power \\
VLM & vision--language model \\
WSD & Web Satellite Dataset \\
YOLO & You Only Look Once \\
\end{longtable*}}
\setcounter{table}{0}

\section{Introduction}

Spacecraft inspection requires vision systems that can identify components such as spacecraft bodies, solar arrays, antennas, and thrusters for navigation, characterization, servicing, docking, anomaly inspection, and post-launch monitoring. Prior work has studied real-time satellite component recognition, onboard spacecraft feature detection, lightweight characterization of unknown non-cooperative spacecraft, and context-based component detection \cite{mahendrakar2021realtimeyolov5,mahendrakar2023spaceyolo,mahendrakar2024noncooperative,mahendrakar2024spy}. These tasks remain difficult when targets are unfamiliar, visually complex, or viewed under changing conditions.

\begin{figure*}[h]
\centering
\resizebox{\textwidth}{!}{%
\begin{tikzpicture}[
    font=\scriptsize,
    >=Latex,
    card/.style={
        draw=#1,
        fill=#1!7,
        rounded corners=4pt,
        line width=0.55pt,
        align=left,
        text width=2.15cm,
        minimum height=2.65cm,
        inner xsep=5pt,
        inner ysep=5pt
    },
    chip/.style={
        draw=#1,
        fill=#1!8,
        rounded corners=3pt,
        line width=0.5pt,
        align=center,
        text width=1.90cm,
        minimum height=0.95cm,
        inner sep=3pt
    },
    phase/.style={
        draw=#1,
        fill=#1!90,
        text=white,
        rounded corners=2pt,
        font=\tiny\bfseries,
        inner xsep=6pt,
        inner ysep=3pt
    },
    stage/.style={
        circle,
        draw=#1,
        fill=#1,
        text=white,
        font=\tiny\bfseries,
        minimum size=0.45cm,
        inner sep=0pt
    },
    arrow/.style={
        ->,
        line width=0.65pt,
        draw=black!70
    }
]

\def\xA{0.0}
\def\xB{2.9}
\def\xC{5.8}
\def\xD{8.7}
\def\xE{11.6}
\def\xF{14.5}

\node[phase=PreFlight, minimum width=5.40cm]
    at (1.45, 2.95) {PRE-LAUNCH MODEL INTEGRATION};

\node[phase=OrbitBlue, minimum width=11.20cm]
    at (10.15, 2.95) {ON-ORBIT PROMPT-DRIVEN DEPLOYMENT};

\node[
    draw=black!30,
    fill=black!4,
    rounded corners=3pt,
    line width=0.4pt,
    minimum width=2.50cm,
    minimum height=1.40cm,
    inner sep=0pt
] (img1) at (\xA, 1.70) {
    \includegraphics[width=2.50cm,height=1.40cm,keepaspectratio]{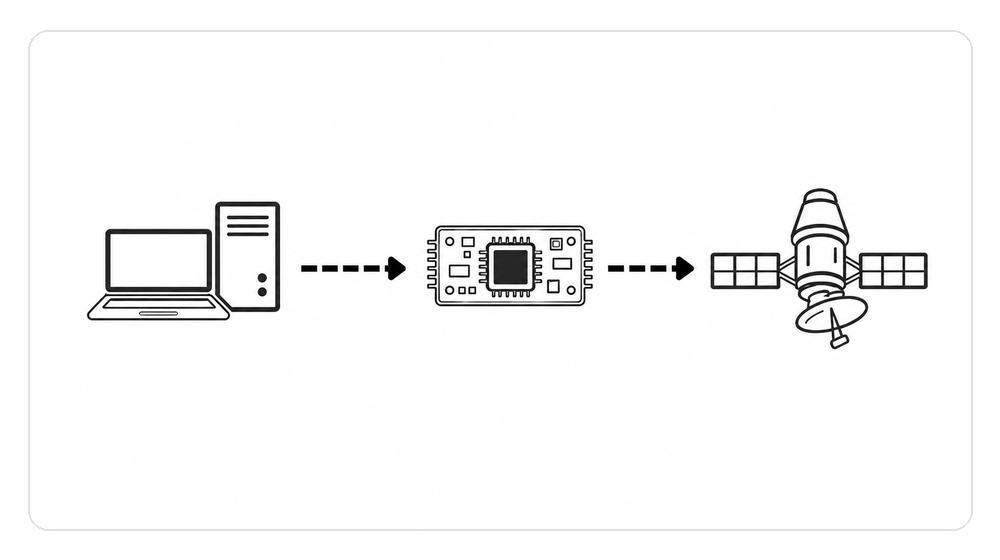}
};

\node[
    draw=black!30,
    fill=black!4,
    rounded corners=3pt,
    line width=0.4pt,
    minimum width=2.50cm,
    minimum height=1.40cm,
    inner sep=0pt
] (img2) at (\xB, 1.70) {
    \includegraphics[width=2.50cm,height=1.40cm,keepaspectratio]{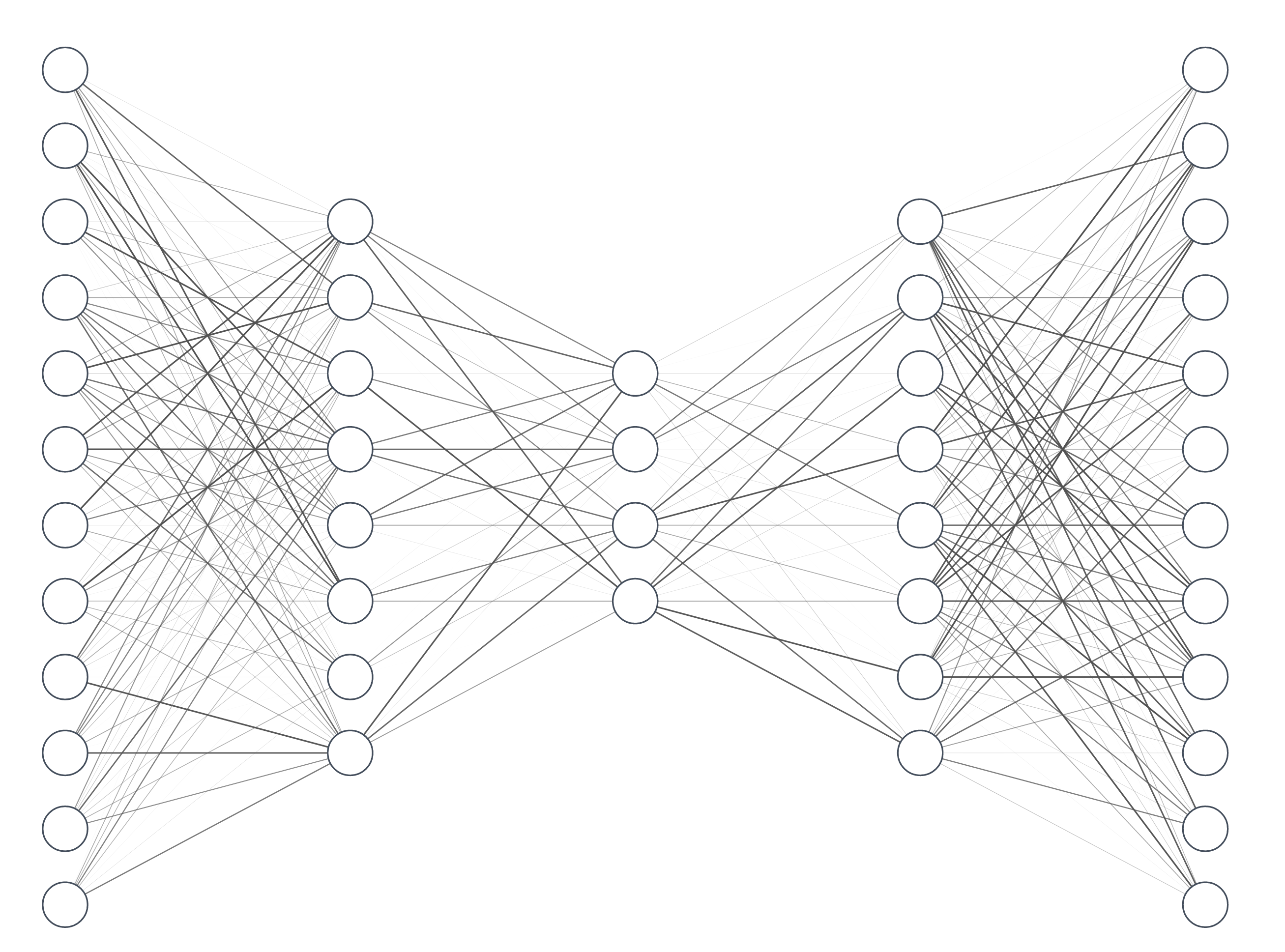}
};

\node[
    draw=black!30,
    fill=black!4,
    rounded corners=3pt,
    line width=0.4pt,
    minimum width=2.50cm,
    minimum height=1.40cm,
    inner sep=0pt
] (img3) at (\xC, 1.70) {
    \includegraphics[width=2.50cm,height=1.40cm,keepaspectratio]{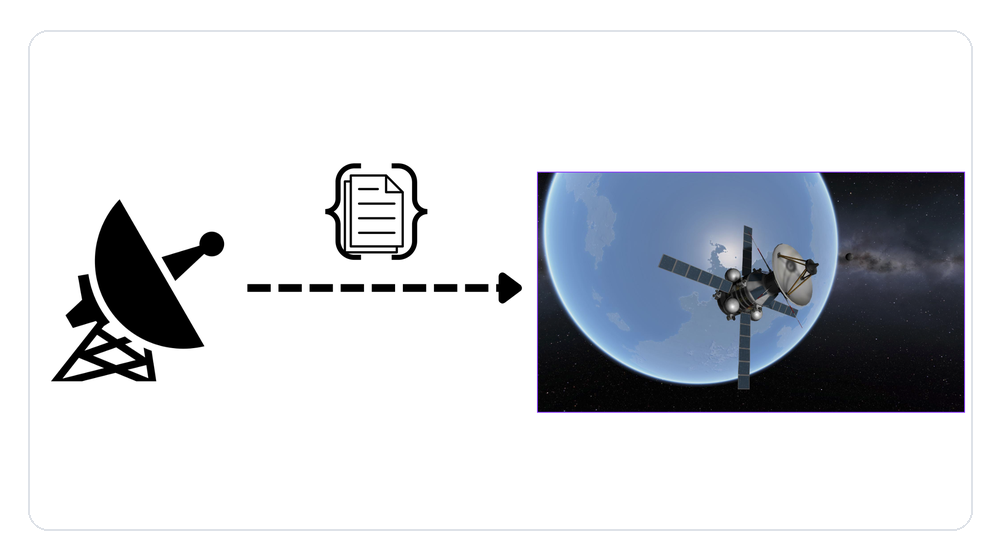}
};

\node[
    draw=black!30,
    fill=black!4,
    rounded corners=3pt,
    line width=0.4pt,
    minimum width=2.50cm,
    minimum height=1.40cm,
    inner sep=0pt
] (img4) at (\xD, 1.70) {
    \includegraphics[width=2.50cm,height=1.40cm,keepaspectratio]{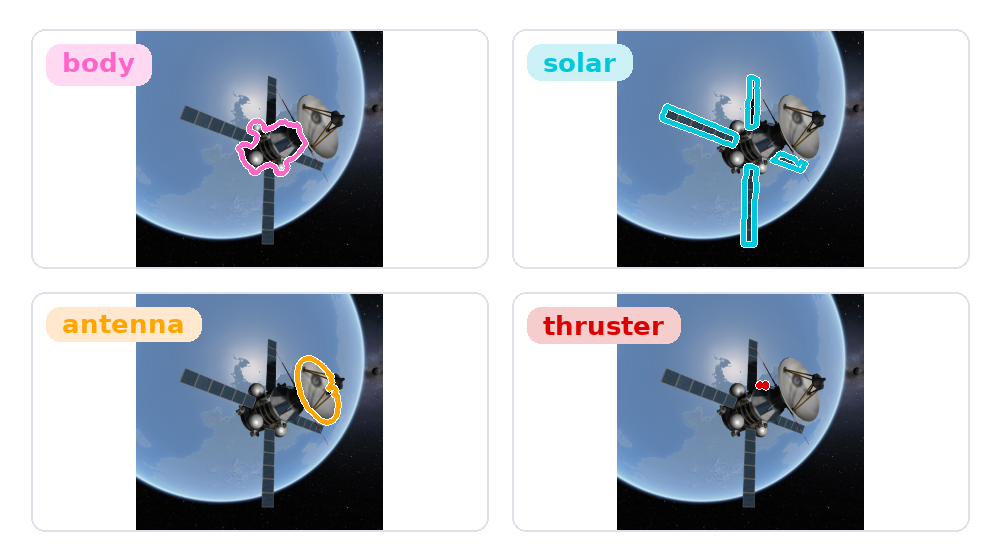}
};

\node[
    draw=black!30,
    fill=black!4,
    rounded corners=3pt,
    line width=0.4pt,
    minimum width=2.50cm,
    minimum height=1.40cm,
    inner sep=0pt
] (img5) at (\xE, 1.70) {
    \includegraphics[width=2.50cm,height=1.40cm,keepaspectratio]{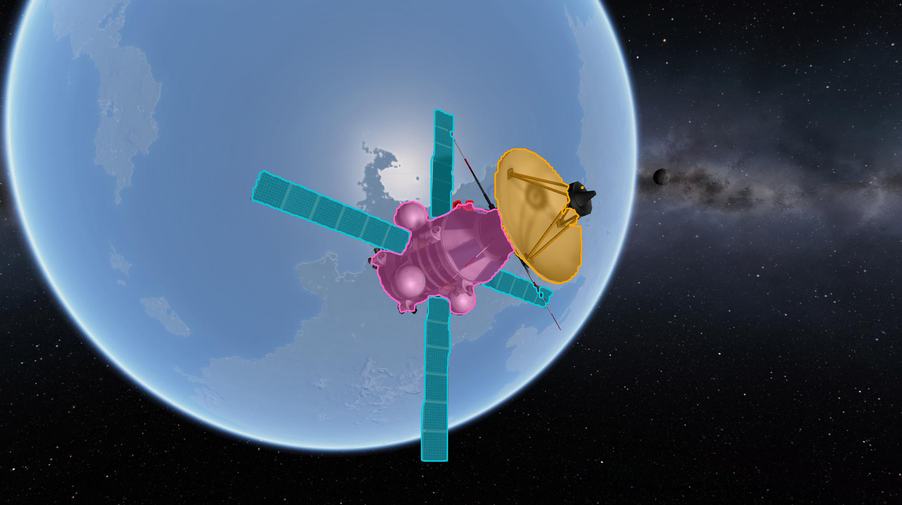}
};

\node[
    draw=black!30,
    fill=black!4,
    rounded corners=3pt,
    line width=0.4pt,
    minimum width=2.50cm,
    minimum height=1.40cm,
    inner sep=0pt
] (img6) at (\xF, 1.70) {
    \includegraphics[width=2.50cm,height=1.40cm,keepaspectratio]{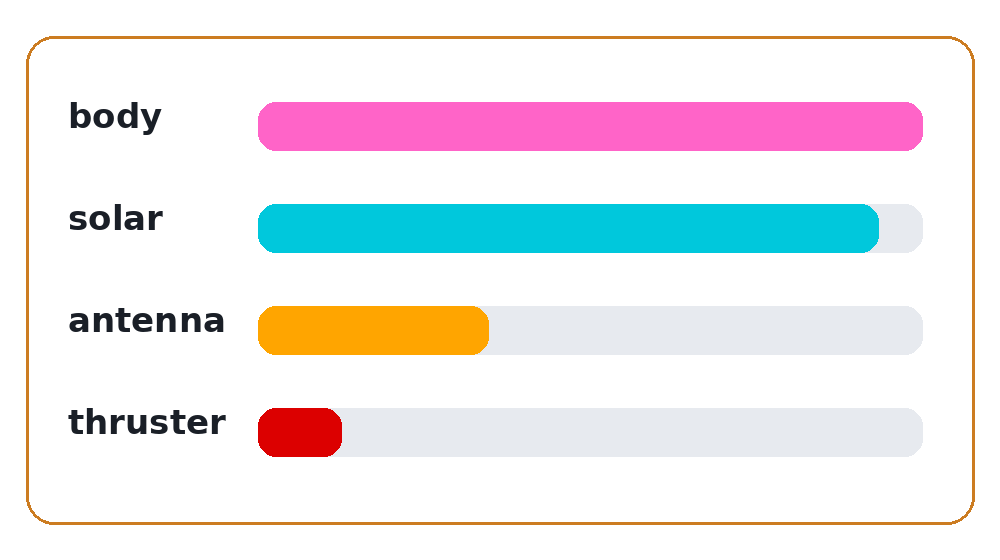}
};

\node[card=PreFlight] (pretrain) at (\xA, -0.65) {
    \textbf{Promptable VLM\\adapted pre-launch}\\[2pt]
    SAM3 encoder\\adapted without\\labels and\\integrated\\onboard.
};

\node[card=PreFlight] (frozen) at (\xB, -0.65) {
    \textbf{Frozen-weight\\deployment}\\[2pt]
    Weights stay fixed\\after launch: no\\retraining or\\weight uplinks.
};

\node[chip=OrbitBlue] (image) at (\xC, -0.10) {
    \textbf{Inspection image}\\
    on-orbit view
};
\node[chip=PromptPurple] (prompt) at (\xC, -1.20) {
    \textbf{Text prompt}\\
    ground-encoded,\\32 KiB uplink
};

\begin{scope}[on background layer]
\node[
    draw=black!18,
    fill=SoftGray,
    rounded corners=5pt,
    fit=(image)(prompt),
    minimum height=2.65cm,
    minimum width=2.50cm,
    inner sep=5pt
] (inputbox) {};
\end{scope}

\node[card=OrbitBlue] (inference) at (\xD, -0.65) {
    \textbf{Frozen image--prompt\\inference}\\[2pt]
    Fixed prompts and thresholds applied uniformly across images.
};

\node[card=MaskGreen] (masks) at (\xE, -0.65) {
    \textbf{Instance-mask\\outputs}\\[3pt]
    \textcolor{magenta!75!black}{spacecraft body}\\[1pt]
    \textcolor{cyan!70!black}{solar array}\\[1pt]
    \textcolor{orange!85!black}{antenna}\\[1pt]
    \textcolor{red!75!black}{thruster}
};

\node[card=MetricOrange] (metrics) at (\xF, -0.65) {
    \textbf{Offline held-out evaluation}\\[2pt]
    Per-class AP and overall mAP at AP@0.50 and AP@0.50:0.95.
};

\node[stage=PreFlight]    at (img1.north west) {1};
\node[stage=PreFlight]    at (img2.north west) {2};
\node[stage=PromptPurple] at (img3.north west) {3};
\node[stage=OrbitBlue]    at (img4.north west) {4};
\node[stage=MaskGreen]    at (img5.north west) {5};
\node[stage=MetricOrange] at (img6.north west) {6};

\draw[arrow] (pretrain.east)  -- (frozen.west);
\draw[arrow] (frozen.east)    -- (inputbox.west);
\draw[arrow] (inputbox.east)  -- (inference.west);
\draw[arrow] (inference.east) -- (masks.west);
\draw[arrow] (masks.east)     -- (metrics.west);

\node[
    align=center,
    font=\tiny,
    text width=14cm
] at (7.25, -2.55) {
    Post-launch semantic expansion is achieved by changing the prompt, not the deployed model weights.
};

\end{tikzpicture}%
}
\caption{
Prompt-driven post-launch semantic expansion pipeline.
A promptable vision--language segmentation model is adapted without labels and integrated before launch, and its
weights stay fixed after launch. New spacecraft component objectives are introduced through natural-language
prompts, encoded on the ground and uplinked as 32~KiB embeddings,
combined with on-orbit imagery onboard, with one image-encoder pass per frame and one decoder pass per prompt, and evaluated offline using instance-segmentation AP metrics.
}
\label{fig:prompt_pipeline}
\end{figure*}

On-orbit model updates are harder than ground-based ones because they need large data transfers over limited communication windows and renewed software validation \cite{nasa2024smallsat,nasa2022softwareassurance}. Vision--language models offer an alternative, since new inspection targets can be specified through text prompts rather than fixed pre-launch class lists. This builds on image--text learning, open-vocabulary detection, and promptable segmentation \cite{radford2021transferable,minderer2022simple,liu2024grounding,carion2026sam}, including recent work on post-launch spacecraft inspection \cite{welsh2026postlaunch}. In the concept shown in Fig.~\ref{fig:prompt_pipeline}, a promptable segmentation model is adapted before launch and deployed with fixed weights, and new inspection goals are introduced after launch through text prompts.

The main challenge is deployment cost. Large vision--language models may perform well offline, but onboard systems are constrained by size, weight, power, memory, and compute \cite{nasa2024smallsat,gardill2023edgecomputing}. We study whether prompt-driven spacecraft inspection can retain semantic flexibility while reducing model cost through quantization and pruning, and whether label-free adaptation of the image encoder before launch can make the model more robust to shadow. Quantization and pruning reduce model size and inference cost \cite{han2016deepcompression,jacob2018quantization}, and related spacecraft-perception work has designed resource-constrained FPGA hardware for satellite component feature extraction \cite{ekblad2023fpga}. Space-domain pre-training and physics-grounded synthetic data may reduce the domain gap \cite{foutter2025spacellava,issitt2026syntheticdata}.

Component scale is a central difficulty. Large structures such as bodies and solar arrays often have clearer boundaries, while antennas and thrusters may be thin, low contrast, occluded, or viewpoint-dependent \cite{mahendrakar2024spy}. A compressed model may therefore remain useful for large structures while failing on smaller components. We evaluate this tradeoff using per-component accuracy, overall accuracy, speed, memory use, and edge-hardware feasibility.

The main contributions are:
\begin{enumerate}
    \item We evaluate frozen SAM3 on the WSD test set with three prompt families and compare it against supervised YOLO11 models on the same split.
    \item We adapt the image encoder before launch without labels, and confirm on held-out test photos that this improves robustness to simulated shadow while leaving clean accuracy unchanged.
    \item We study pruning of the encoder MLPs with label-free distillation and weight-only INT8 quantization, and report their accuracy on the validation set.
    \item We report deployment cost, including latency, energy, and memory, on a Jetson AGX Orin emulating an Orin Nano 4GB in the 10 W mode, and on a Dell Pro Max with GB10 for comparison.
\end{enumerate}

\section{Related Work}
\label{sec:related_work}

\subsection{Spacecraft Component Detection and Non-Cooperative Target Inspection}

Spacecraft component detection has been studied across optical imagery, depth data, point clouds, and instance-segmentation benchmarks. Early component-level work moved beyond whole-spacecraft detection by identifying structures such as solar arrays, antennas, bodies, and other appendages, which matter for inspection and close-proximity reasoning. Dung et al. introduced a dataset for spacecraft detection, segmentation, and parts recognition, supporting more detailed evaluation than single-object spacecraft localization~\cite{dung2021spacecraftdataset}. Chen et al. studied satellite component detection in optical images using R-CNN-style detectors and later extended this direction to instance segmentation networks~\cite{chen2020satellitecomponents,chen2021instancesegmentation}. Other work has considered non-image or multimodal geometry, including robust component detection in point clouds and 3D component segmentation for non-cooperative spacecraft~\cite{wei2018spacecraftpointclouds,zhao2022componentsegmentation}. Together, these studies show that component-level perception is a distinct problem from spacecraft detection alone. The system must localize small, irregular, and often viewpoint-dependent structures rather than simply find the target vehicle.

Non-cooperative target inspection adds further difficulty because the target may be unknown, partially observed, poorly lit, or viewed from changing relative poses. Pose-estimation surveys and flight demonstrations have shown the importance of vision-based sensing for close-proximity operations and autonomous inspection of unknown objects~\cite{opromolla2017posereview,fourie2014inspection}. Recent work has therefore focused on stronger feature recognition and segmentation methods for resident space objects and spacecraft components, including instance segmentation for noncooperative resident space objects and networks that combine gray images with depth maps for component segmentation~\cite{faraco2022rsosegmentation,liu2024filteringregret}. These methods improve spacecraft-specific perception, but they generally assume a fixed model and fixed set of component categories. In contrast, the present work studies whether prompt-driven vision--language models can support component-level inspection while preserving the ability to introduce new semantic targets after launch.

\subsection{Vision--Language Models for Open-Vocabulary Detection and Segmentation}

Vision--language models have expanded object detection beyond fixed category lists by using text to define what the model should find. Early open-vocabulary detectors used image captions and language supervision to recognize object categories not fully specified during detector training~\cite{zareian2021openvocabulary}. MDETR framed detection as a multimodal grounding problem, linking text phrases to image regions in an end-to-end model~\cite{kamath2021mdetr}. Other work adapted image--text models to detection through knowledge distillation or grounded pre-training, allowing detectors to use language embeddings and referring expressions as part of the detection process~\cite{gu2022vild,li2022glip}. RegionCLIP further moved this idea toward region-level image--text alignment, while Detic showed that image-level supervision could scale detection to very large vocabularies~\cite{zhong2022regionclip,zhou2022detic}. Language conditioning is attractive for spacecraft inspection because a target class can be described in words rather than restricted to a small closed set chosen before deployment.

A related line of work extends open-vocabulary recognition from boxes to pixel-level segmentation. LSeg introduced language-driven semantic segmentation, where text embeddings are used to guide dense labeling~\cite{li2022lseg}. OpenSeg scaled open-vocabulary segmentation using image-level labels, showing that segmentation models can benefit from broader language-supervised training~\cite{ghiasi2022openseg}. OVSeg further adapted CLIP-style representations to mask-level segmentation, improving the ability to segment categories described by text~\cite{liang2023ovseg}. Pixel-level output matters for spacecraft inspection, where the useful result for a body, solar array, antenna, or thruster is often a mask instead of a box. However, most open-vocabulary detection and segmentation work is evaluated on terrestrial image benchmarks. Spacecraft imagery differs in scale, lighting, viewpoint, background, and component geometry, so the reliability and deployment cost of these models must be evaluated separately for on-orbit inspection.

\subsection{Promptable Segmentation for Post-Deployment Semantic Expansion}

Promptable segmentation models extend open-vocabulary perception by allowing masks to be produced from prompts rather than from a fixed segmentation head alone. Segment Anything introduced a general promptable segmentation model that can produce masks from spatial prompts, SAM2 extended this direction to images and videos, and SAM3 extends it to visual concepts specified through language~\cite{kirillov2023segmentanything,ravi2025sam2,carion2026sam}. Other work has broadened the prompting interface beyond points and boxes. SEEM and X-Decoder connect pixel-level prediction with image and language inputs, while SegGPT studies segmentation through in-context examples~\cite{zou2023seem,zou2023xdecoder,wang2023seggpt}. For post-deployment use, their key property is that specifying a target is separate from retraining a model, so the deployed system can be queried with new prompts instead of being rebuilt for every new class.

Recent work has also improved mask quality, semantic granularity, and adaptation of promptable segmentation models. HQ-SAM improves the quality of SAM-style masks, Semantic-SAM adds recognition and multi-granularity segmentation, and PerSAM studies one-shot personalization of SAM for a target concept~\cite{ke2023highqualitysam,li2024semanticsam,zhang2024persam}. Visual in-context prompting further shows that visual examples can guide a model toward new segmentation tasks without conventional retraining~\cite{li2024visualincontext}. For spacecraft inspection, these ideas suggest a path toward post-launch semantic expansion, in which a model is integrated before launch and new component targets are specified later through prompts. These models are rarely evaluated on spacecraft imagery or under low-SWaP limits, which is the setting we study.

\subsection{Low-SWaP Neural Network Deployment}

Low-SWaP deployment needs models that are small, fast, and practical to run on limited hardware, as well as accurate. Model compression methods address this problem by reducing memory use and inference cost while trying to preserve task performance. Broad surveys identify quantization and pruning as two of the most common approaches for compressing deep neural networks~\cite{cheng2018modelcompression}. Pruning removes weights, channels, or other model components that contribute less to the final prediction, and has been studied through channel-pruning methods, importance-based pruning, and automated compression policies for mobile devices~\cite{he2017channelpruning,molchanov2019importancepruning,he2018amc}. Quantization reduces the numerical precision of model weights or activations, allowing lower-memory and faster inference. Post-training quantization, adaptive rounding, and learned step-size quantization show that reduced-precision models can often be deployed with limited retraining or calibration~\cite{banner2019posttrainingquantization,nagel2020adaround,esser2020learnedstepsize}.

Compression produces real speed or power gains only when the target platform can use the compressed model efficiently. Prior work on low-power inference systems and neural network accelerators shows that practical deployment depends on the interaction between model structure, memory movement, arithmetic precision, and hardware support~\cite{chen2017eyeriss,lane2016deepx}. This issue is especially relevant for spacecraft inspection, where onboard systems face tight limits on power, mass, memory, and compute. In this work, quantization, pruning, and edge-hardware evaluation are treated as near-term paths for reducing the cost of prompt-driven spacecraft inspection.

\subsection{Space-Domain Adaptation, Synthetic Data, and Efficient Model Architectures}

Models trained on everyday images often face a large visual gap when applied to satellite, remote-sensing, or spacecraft imagery, which makes space-domain adaptation a natural direction. Remote-sensing foundation models address this issue by pre-training on domain-specific imagery, including temporal, multispectral, and multiscale data. SatMAE, RingMo, and Scale-MAE show that masked-image pre-training can improve representations for satellite and geospatial imagery, while RemoteCLIP and SkySense extend this direction to vision--language and multimodal remote-sensing models~\cite{cong2022satmae,sun2023ringmo,reed2023scalemae,liu2024remoteclip,guo2024skysense}. Although Earth-observation imagery differs from close-range spacecraft inspection, these works support the broader idea that space-domain pre-training can reduce the gap between general-purpose vision models and space-relevant data.

Synthetic data is also widely used in spacecraft perception because real labeled imagery of non-cooperative spacecraft is limited. SPEED+ studies spacecraft pose estimation across a domain gap, while photorealistic rendering has been used to train deep models for spacecraft pose estimation when real flight data is scarce~\cite{park2022speedplus,proenca2020photorealisticrendering}. These datasets and rendering pipelines show that simulation can help build space-specific training and evaluation data, but they also highlight the need to test whether models transfer to realistic imagery. In parallel, efficient architectures such as MobileNetV2 and MobileViT show that useful vision models can be designed for mobile and resource-limited devices~\cite{sandler2018mobilenetv2,mehta2022mobilevit}. Two complementary strategies for prompt-driven spacecraft inspection follow from this work. One adapts models before launch using space-relevant data, and the other reduces deployment cost with architectures or compression methods suitable for edge-class hardware.

\section{Methods}
\label{sec:methods}

We formulate the study as a deployment-oriented evaluation of promptable vision--language perception for post-launch spacecraft inspection. The objective is to determine whether new spacecraft inspection targets can be added through natural-language prompts while keeping the onboard model fixed. This differs from conventional supervised spacecraft component detection, where the class set is usually fixed during training and new targets require additional labeled data, retraining, and validation~\cite{mahendrakar2023spaceyolo,mahendrakar2024noncooperative,mahendrakar2024spy}. Because post-launch model updates are constrained by uplink bandwidth, onboard storage, software assurance, and low-SWaP requirements, we evaluate both segmentation accuracy and deployment feasibility.

\subsection{Prompt-only segmentation protocol}

Let \(x_i\) denote an inspection image and let
\[
\mathcal{Y}_i = \{(m_{ij}, c_{ij})\}_{j=1}^{n_i}
\]
be the set of ground-truth instance masks \(m_{ij}\) and component labels \(c_{ij}\). For each component class \(c\), the model receives a text prompt \(p_c\) and produces predicted masks
\[
\widehat{\mathcal{Y}}_{i,c}
=
\{(\widehat{m}_{ik}, \widehat{s}_{ik})\}_{k=1}^{K_i},
\]
where \(\widehat{m}_{ik}\) is a predicted mask and \(\widehat{s}_{ik}\) is the associated confidence score. The target categories include large spacecraft structures, such as the body and solar arrays, and smaller appendages, such as antennas and thrusters.

The primary model is SAM3, evaluated as a frozen promptable segmentation model for visual concepts specified through language~\cite{carion2026sam}. No gradients are computed, no weights are updated, and no spacecraft-specific fine-tuning is performed during the prompt-only evaluation. Each image is processed using fixed prompts, fixed global thresholds, and no manual post-processing. We use the released checkpoint (\texttt{facebook/sam3}, revision \texttt{3c879f3}) in bfloat16 at 1008~px, with a score threshold of 0.05, a mask threshold of 0.40, and four prompts per image, with the thresholds and prompts unchanged from~\cite{welsh2026postlaunch}. This protocol isolates the value of prompt-driven semantic expansion from task-specific tuning and better reflects a post-launch setting in which the deployed model is not modified.

\subsection{Prompt design and dataset}
\label{sec:data}

We compare three prompt families, with one wording per class in each family (Table~\ref{tab:prompts}). The first uses short category-name prompts, such as ``spacecraft body,'' ``solar array,'' ``antenna,'' and ``thruster.'' These represent the simplest form of semantic expansion. The second uses structured geometric prompts that describe appearance, such as ``solar panel array wing extending from the spacecraft'' or ``thruster or engine nozzle on the spacecraft.'' These are the prompts used for every SAM3 result unless stated otherwise. The third uses functional prompts that combine purpose plus shape, such as ``the propulsion thruster nozzle used to change the spacecraft orbit or attitude, a small cone or bell on the spacecraft.'' This comparison tests whether text descriptions provide useful localization cues beyond the class name alone.

\begin{table}[H]
\caption{Prompts for each prompt family and component class. The structured geometric prompts are those of~\cite{welsh2026postlaunch}.}
\label{tab:prompts}
\centering
\small
\setlength{\tabcolsep}{5pt}
\begin{tabularx}{\textwidth}{llX}
\hline
Prompt family & Class & Prompt \\
\hline
Category name & Spacecraft body & ``spacecraft body'' \\
 & Solar array & ``solar array'' \\
 & Antenna & ``antenna'' \\
 & Thruster & ``thruster'' \\
Structured geometric & Spacecraft body & ``satellite body or spacecraft bus, the main boxy or cylindrical structure'' \\
 & Solar array & ``solar panel array wing extending from the spacecraft'' \\
 & Antenna & ``satellite dish antenna or communication antenna boom, a circular parabolic reflector or thin rod extending outward from the spacecraft'' \\
 & Thruster & ``thruster or engine nozzle on the spacecraft'' \\
Functional & Spacecraft body & ``the spacecraft bus that houses the payload and electronics, the central structure the appendages attach to'' \\
 & Solar array & ``the solar array that generates electrical power, a flat panel wing attached to the spacecraft'' \\
 & Antenna & ``the communications antenna used to send and receive radio signals, a dish reflector or rod mounted on the satellite'' \\
 & Thruster & ``the propulsion thruster nozzle used to change the spacecraft orbit or attitude, a small cone or bell on the spacecraft'' \\
\hline
\end{tabularx}
\end{table}

The evaluation uses the Web Satellite Dataset (WSD) of web photos of spacecraft~\cite{mahendrakar2024noncooperative}, originally annotated for object detection, with the instance masks for four component classes added in~\cite{welsh2026postlaunch}. The training split has 1433 images, and its labels are never read by the adaptation in this work. The validation split has 250 images with 1722 instances from 249 source photos, and the test split has 129 images with 871 instances from 129 source photos. Rotated copies of one photo are grouped as a single source photo. The test split is held out by photo, not by spacecraft. The photos were collected in batches of web searches for particular components. The test split includes 80 photos from the thruster search and 46 from the solar-array search, and 186 of the 250 validation images come from the thruster search, so component class and object size are confounded. We separately analyze large structures and smaller appendages because object scale strongly affects localization difficulty. Large structures may dominate aggregate performance, while small components such as antennas and thrusters may be more relevant for detailed inspection and anomaly assessment.

We also use synthetic renders of 17 spacecraft models, with 15 poses each at Sun phase angles of 30, 60, and 90 degrees (P30, P60, and P90), which we call the rendered Sun phase set. The test phase set uses the next 15 poses per spacecraft and does not overlap with the validation phase set. To test robustness to shadow, we create shadowed copies of the validation and test photos with a shadow simulator whose two modes are matched to how a render of the same pose darkens at Sun phase angles of 60 and 90 degrees. A terminator edge along a random direction crosses the union of the ground-truth parts and leaves up to 55\% of the object in shadow in the 60 degree mode and up to 90\% in the 90 degree mode, and the lit side is dimmed to between 90\% and 100\% of its brightness at 60 degrees and between 80\% and 100\% at 90 degrees. The copies use a fixed seed. The validation split gives the dark60 and dark90 sets, and the test split gives T60 and T90, with T0 denoting the clean test split.

\subsection{Label-free encoder adaptation before launch}
\label{sec:adapt}

We treat adaptation as a deployment design variable. SAM3 inherits visual and semantic priors from large-scale vision--language and segmentation pre-training, following the broader trend of using natural-language supervision and open-vocabulary grounding to specify new visual categories at inference time~\cite{radford2021transferable,minderer2022simple,liu2024grounding}. Spacecraft imagery differs from common terrestrial imagery, in particular in its harsh shadows, so we adapt the image encoder before launch without labels.

The adaptation trains LoRA adapters~\cite{hu2022lora} of rank $r=8$ on the query and value projections of all 32 attention layers of the SAM3 image encoder, a ViT, about 1.05~M parameters, together with a projection head used only for the loss. The released weights stay frozen, and the decoder, which holds the detector and mask head, is never modified. The adapters are merged into the weights at export, so the inference cost and the prompt interface are unchanged.

The training task is dense contrastive learning~\cite{wang2021densecl} with a symmetric InfoNCE loss~\cite{oord2018cpc}. A token on the spacecraft in a dark image must find the token at the same location in the bright image, and tokens from other spacecraft in the batch serve as negatives. Only tokens from the spacecraft region are used, and the four component classes are never used. For the adapted model, each pair is a WSD training photo and a shadowed copy from the simulator in Section~\ref{sec:data}, at the same 60 and 90 degree modes that build the shadowed validation and test sets. Here the shadow falls on the spacecraft region instead of the ground-truth parts, and the region is the output of frozen SAM3 for the prompt ``satellite.'' For the 352 of the 1433 photos where SAM3 finds nothing for this prompt, a fallback takes the pixels that differ from the border color as the region, or the whole frame if nothing stands out. No label is read. A second variant pairs the same render pose under a 30 degree Sun phase and a 60 or 90 degree Sun phase.

To keep the frozen decoder usable, we add an anchor loss, the relative mean squared error to the FPN features of the released encoder on the bright image. We also check the cosine similarity of held-out tokens against the released encoder every epoch and stop when it falls below 0.95. A run normally exports its last epoch above that bound, but runs that fell below it after the first epoch were exported at that epoch, so some runs in Fig.~\ref{fig:drift} lie below 0.95. As a negative control, we train masked-feature prediction~\cite{wei2022maskfeat} with the same LoRA adapters and anchor loss. The adapted model uses our planned anchor weight of 10 and a learning rate of $5\times10^{-5}$, the best of the three swept rates on clean validation AP, with three seeds. Each seed trained for 10 epochs without reaching the 0.95 stop, and took about 167~min on a slice of an NVIDIA H200 GPU with two of its seven compute units and 35~GB of memory. For each training source, the sweep on validation covered ten configurations, including the adapted model, with three learning rates ($5\times10^{-5}$, $10^{-4}$, and $3\times10^{-4}$) at an anchor weight of 10, anchor weights of 0, 0.1, 1, 3, and 5 at one learning rate, and the masked-feature control at anchor weights of 1 and 10 (Fig.~\ref{fig:drift}). In exploratory validation checks, each contrastive run trained on WSD photos that we scored under shadow lost less to it than frozen SAM3, with unchanged clean accuracy. This setting was among the most robust and held across its three seeds, so it went to the test set once (Section~\ref{sec:rules}).

\subsection{Low-SWaP deployment evaluation}

In addition to segmentation accuracy, we evaluate model configurations under low-SWaP deployment constraints. For each configuration, we record model size, parameter count, peak memory usage, inference latency, and segmentation performance. This reflects the constraints of small spacecraft and space edge-computing systems, where onboard compute, storage, power, and thermal budgets are limited~\cite{nasa2024smallsat,gardill2023edgecomputing}. We also treat software assurance as part of the deployment problem. Beyond the data transfer itself, a model update has to pass validation and mission assurance~\cite{nasa2022softwareassurance}.

We study two compression mechanisms. The first is pruning, which reduces storage and compute requirements~\cite{han2016deepcompression}. We prune 30\% of the channels in each of the 32 MLPs of the image encoder, from 4736 to 3328 channels, which reduces the model from 840.4~M to 748.1~M parameters. Channels are ranked by the FLAP score~\cite{an2024flap}, $\operatorname{Var}[a_j]\,\lVert W_{:,j}\rVert^2$, where $a_j$ is the activation of hidden channel $j$ and $W$ is the weight of the second MLP layer.
The mean activations of the dropped channels are folded into the bias of that layer, and the score is calibrated without labels on 64 WSD training photos. Accuracy is recovered by label-free distillation toward the FPN features of the unpruned encoder with a relative mean squared error, using clean and shadowed WSD training photos. Only the image encoder is trained, for 3 epochs at a learning rate of $10^{-5}$, which takes 57~min on a slice of an NVIDIA H200 GPU. Second, we evaluate reduced-precision inference. Quantization can reduce memory use~\cite{jacob2018quantization}, but it may degrade mask quality for small or low-contrast components. FP16 is the precision used on the board. INT8 is applied as weight-only quantization, with one scale per output channel, on the 192 linear layers of the image encoder. Each layer is dequantized to FP16 for the matrix product, so this form of INT8 saves memory rather than compute. For both mechanisms, we report accuracy on the clean and shadowed validation sets.

Deployment cost is measured on a Jetson AGX Orin developer kit flashed to emulate an Orin Nano 4GB~\cite{nvidia2025emulation}, with 3.9~GiB of visible memory.
The board runs L4T 36.4.7 in the 10~W power mode with the GPU clock locked at 624.75~MHz and no desktop, using PyTorch 2.10.0, Transformers 5.1.0, and CUDA 12.6. All board results therefore come from an AGX Orin emulating an Orin Nano 4GB. In the edge export, the text encoder, with 353.5~M of the 840.4~M parameters, is not deployed. The embeddings of the four benchmark prompts are computed once on the ground in FP32 and stored next to the weights. A new prompt after launch would be encoded on the ground in the same way and uplinked as a 32~KiB embedding (32 tokens of 256 FP32 values), so there is still no weight uplink. The edge model has 486.9~M parameters for the frozen model and 394.6~M for the pruned model. Weights are loaded directly onto the GPU, because the board has unified memory and a CPU copy would hold them twice. Each prompt's decoder output is post-processed and moved off the GPU before the next prompt, and the benchmark claims a single GPU memory pool after clearing the page cache and does not release it.

Each run uses FP16, a batch size of 1, and four prompts per frame, at input sizes of 672~px and 1008~px, with 20 warm-up frames and 200 timed frames over 40 validation images. The timed stages are preprocessing, the image encoder once per frame, the decoder once per prompt, and post-processing, with GPU synchronization around each stage. The cached text encoding and image decoding are not timed. Power is sampled every 200~ms with \texttt{tegrastats}, and module power is the sum of the \texttt{VDD\_GPU\_SOC}, \texttt{VDD\_CPU\_CV}, and \texttt{VIN\_SYS\_5V0} rails. Idle power is measured for 30~s and is not subtracted, and energy per frame is the mean power over the timed frames divided by the frame rate. These are the rails of the AGX module, so absolute power and energy describe the AGX Orin in emulation, and we expect only ratios between models to carry over to an Orin Nano. As a fidelity check, we compute the cosine similarity between the board scores and those of the FP32 model on the first 20 images. Each model and input size is run three times, a first run plus two repeats in the order frozen, pruned, pruned, frozen, and we fixed how the repeats would be analyzed before running them. The saving from pruning is one minus the ratio of the pruned mean to the frozen mean, with its range taken over all run pairs. Because the LoRA adapters are merged, the adapted model has the architecture and cost of frozen SAM3, so the comparison between the frozen and pruned models isolates pruning. INT8 is compared with FP16 on the board in the same alternating order, over 200 frames.

To see what a larger edge computer changes, we repeat the frozen, pruned, and YOLO11n runs on a Dell Pro Max with GB10, a desktop system whose NVIDIA GB10 chip pairs a Blackwell GPU with 128~GB of unified memory, using PyTorch 2.14.1, Transformers 5.1.0, and CUDA 13.0. It uses the same edge exports, images, prompts, and frame counts, with each SAM3 model run twice in the same alternating order and YOLO11n once. Because memory is not tight there, the four prompts are post-processed together in one step, which gives the same outputs as the prompt-by-prompt post-processing the board needs for memory. This system needs no claimed memory pool, and it has no \texttt{tegrastats}, so its power is the GPU power reported by \texttt{nvidia-smi}, which leaves out the CPU and memory and cannot be compared with the module power of the board.

\subsection{Confirmatory and exploratory results}
\label{sec:rules}

Model selection used only the validation split. The adapted model was run on the test split once, and its success criterion was fixed beforehand. It passes if the drop gain (Section~\ref{sec:metrics}) is above 0.01 at both T60 and T90, the lower ends of both intervals are above 0, and the clean AP on T0 is no more than 0.01 below that of the frozen model. That same run also scored the functional prompts, the test phase set, and three models chosen earlier on validation. Two are the masked-feature models with the best clean validation AP for each training source, picked under a criterion set in advance, and the third is the contrastive model with an anchor weight of 1, which an earlier validation check had named. Apart from it, the test split was used only for frozen SAM3 and the YOLO baselines, and nothing was selected on it. Everything else in the paper is exploratory, including the design choices made on validation, pruning, INT8 quantization, and the repeated board runs. The pruning intervals we report against the unpruned model come from bfloat16 runs, and Table~\ref{tab:edge} gives FP16 accuracy. No non-inferiority margin was set in advance for pruning, so we give intervals rather than claim non-inferiority. AP is scored with pycocotools, with 95\% intervals from a paired bootstrap over source photos or spacecraft.

\subsection{Evaluation metrics}
\label{sec:metrics}

Predicted masks are matched to ground-truth masks using intersection-over-union,
\[
\operatorname{IoU}(m,\widehat{m})
=
\frac{|m \cap \widehat{m}|}{|m \cup \widehat{m}|}.
\]
A prediction is counted as correct when its class matches the ground-truth class and its IoU exceeds the evaluation threshold. We report AP@0.50 and AP@0.50:0.95. AP@0.50 measures coarse localization, while AP@0.50:0.95 emphasizes mask precision across stricter overlap thresholds. In the results, AP without a threshold refers to AP@0.50, and AP@0.50:0.95 appears only in Table~\ref{tab:test}.

For the shadow experiments, the drop of a model is its clean AP minus its shadowed AP, and the drop gain is the drop of the frozen model minus the drop of the evaluated model, so a positive drop gain means the model loses less to shadow. Small-component AP is the mean AP over antennas and thrusters, and large-component AP is the mean over bodies and solar arrays. Masks are scored with pycocotools~\cite{lin2014coco} using up to 300 detections per image. We report 95\% percentile intervals from 2000 paired bootstrap resamples over source photos (249 for validation and 129 for test) and over whole spacecraft (17) for the rendered sets, with the same resample for every set in a comparison. These intervals cover image sampling only.

The final evaluation reports both perception and deployment metrics. Perception metrics include aggregate mAP, class-wise AP, prompt-family comparisons, and scale-dependent failure modes. Deployment metrics include memory footprint, inference latency, model size, and low-SWaP feasibility. On the board, we report encoder time, time per frame, energy per frame, peak allocated memory, and the cosine similarity of scores against the FP32 model. Together, these metrics evaluate whether prompt-driven semantic expansion can be made practical for onboard spacecraft inspection.
\section{Results}
\label{sec:results}

\subsection{Prompt-only segmentation performance}

\begin{figure}[hbt!]
\centering
\includegraphics[width=\textwidth]{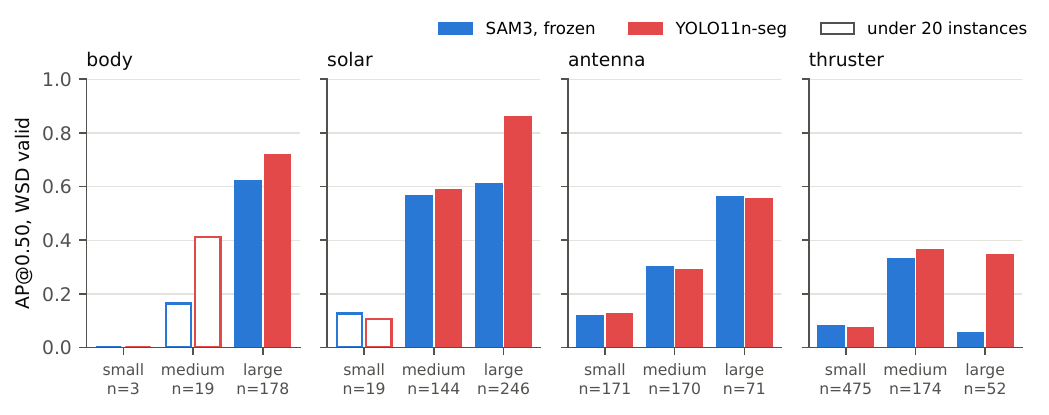}
\caption{Within-class AP@0.50 by COCO area bin on WSD validation for frozen SAM3 and YOLO11n-seg fine-tuned on WSD (seed 0, last checkpoint). The instance count of each bin is under its label, and bins with fewer than 20 instances are drawn hollow.}
\label{fig:sizebins}
\end{figure}

Table~\ref{tab:test} reports frozen SAM3 and the supervised baselines on the WSD test set. With the structured prompts, SAM3 reaches an AP of 0.390, which reproduces the published value of 0.385~\cite{welsh2026postlaunch}, a difference of $+0.005$. Large structures are much easier than small appendages. Bodies and solar arrays exceed antennas and thrusters by 0.468 AP on test (95\% interval [0.395, 0.534]), by 0.381 on validation, and by 0.224 on the P30 renders. The small-component AP on test is 0.156. Supervised YOLO11n shows an even larger gap (0.641, three-seed mean), which suggests that the gap comes mostly from the data rather than from something specific to a vision--language model. One caveat is that class and size are confounded in the test split. A within-class analysis by area on the validation split is shown in Fig.~\ref{fig:sizebins}. Within each class, SAM3's AP rises with object size, for example from 0.117 to 0.300 to 0.562 for antennas. Large thrusters are the exception, where SAM3 reaches 0.052 against 0.343 for YOLO11n on 52 instances.

\begin{table}[hbt!]
\caption{\label{tab:test}Frozen SAM3 and supervised YOLO11-seg on the WSD test split of web spacecraft photos (\nTestImages{} images, \nTestInstances{} instances), with AP@0.50 per class, the class mean, and AP@0.50:0.95.}
\centering
\small
\setlength{\tabcolsep}{4pt}
\sbox{\tabbox}{\begin{tabular}{llccccccc}
\hline
Model & Prompts or training & body & solar & antenna & thruster & small\textsuperscript{a} & AP@0.50 & AP@0.50:0.95\\
\hline
SAM3, published~\cite{welsh2026postlaunch}\textsuperscript{b} & structured & \nTestPublishedBody & \nTestPublishedSolar & \nTestPublishedAntenna & \nTestPublishedThruster & \nTestPublishedSmall & \nTestPublishedAP & \nTestPublishedAPStrict\\
SAM3, this work & structured & \nTestStructuredBody & \nTestStructuredSolar & \nTestStructuredAntenna & \nTestStructuredThruster & \nTestStructuredSmall & \nTestStructuredAP & \nTestStructuredAPStrict\\
SAM3, this work & category names & \nTestNamesBody & \nTestNamesSolar & \nTestNamesAntenna & \nTestNamesThruster & \nTestNamesSmall & \nTestNamesAP & \nTestNamesAPStrict\\
\hline
YOLO11n-seg & WSD train labels\textsuperscript{c} & \nTestYoloNanoBody & \nTestYoloNanoSolar & \nTestYoloNanoAntenna & \nTestYoloNanoThruster & \nTestYoloNanoSmall & \nTestYoloNanoAP & \nTestYoloNanoAPStrict\\
YOLO11s-seg & WSD train labels & \nTestYoloSmallBody & \nTestYoloSmallSolar & \nTestYoloSmallAntenna & \nTestYoloSmallThruster & \nTestYoloSmallSmall & \nTestYoloSmallAP & \nTestYoloSmallAPStrict\\
YOLO11m-seg & WSD train labels & \nTestYoloMediumBody & \nTestYoloMediumSolar & \nTestYoloMediumAntenna & \nTestYoloMediumThruster & \nTestYoloMediumSmall & \nTestYoloMediumAP & \nTestYoloMediumAPStrict\\
YOLO11l-seg & WSD train labels & \nTestYoloLargeBody & \nTestYoloLargeSolar & \nTestYoloLargeAntenna & \nTestYoloLargeThruster & \nTestYoloLargeSmall & \nTestYoloLargeAP & \nTestYoloLargeAPStrict\\
YOLO11x-seg & WSD train labels & \nTestYoloHugeBody & \nTestYoloHugeSolar & \nTestYoloHugeAntenna & \nTestYoloHugeThruster & \nTestYoloHugeSmall & \nTestYoloHugeAP & \nTestYoloHugeAPStrict\\
\hline
\end{tabular}}%
\usebox{\tabbox}\par\vspace{3pt}
\parbox{\wd\tabbox}{\footnotesize\raggedright
\textsuperscript{a}Mean of antenna and thruster.\par
\textsuperscript{b}Copied from~\cite{welsh2026postlaunch}, which used a different AP routine. All other rows are scored with pycocotools.\par
\textsuperscript{c}Fine-tuned from COCO-pretrained checkpoints on the labeled training split at 640~px. The n and s rows are means over three seeds.}
\end{table}

\subsection{Prompt formulation and adaptation effects}

On the test set, the structured prompts exceed the category-name prompts by 0.077 AP [0.041, 0.113]. The bare word ``thruster'' scores an AP of 0.001. By class, the structured prompts gain 0.085 for thrusters, 0.143 for antennas, and 0.085 for bodies, with no difference for solar arrays ($-0.004$). The structured prompts also exceed the functional prompts by 0.164 [0.136, 0.195] on test. This comparison was run in the same test batch as the confirmatory test and is descriptive. On validation, the structured prompts exceed the category names by 0.054, and the category names exceed the functional prompts by 0.098. These comparisons come with two caveats. Each family has one wording, and the structured prompts had a development round on the training split in~\cite{welsh2026postlaunch} while the category names did not.

The label-free adaptation does not raise clean accuracy. On test, the adapted model differs from frozen SAM3 by $+0.002$ [$-0.002$, $+0.005$]. The two masked-feature models with the best clean validation AP are also within 0.01 AP of frozen SAM3 on test, with seed-0 differences of $+0.002$ [$-0.001$, $+0.004$] for the model trained on WSD photos and $+0.002$ [$-0.004$, $+0.008$] for the one trained on renders, and seeds 1 and 2 of both are within 0.001 of frozen SAM3, so they do not improve clean accuracy either. On validation, the render-trained one gained 0.011 (three-seed mean), but it was the best of ten configurations.

\begin{figure}[hbt!]
\centering
\includegraphics[width=\textwidth]{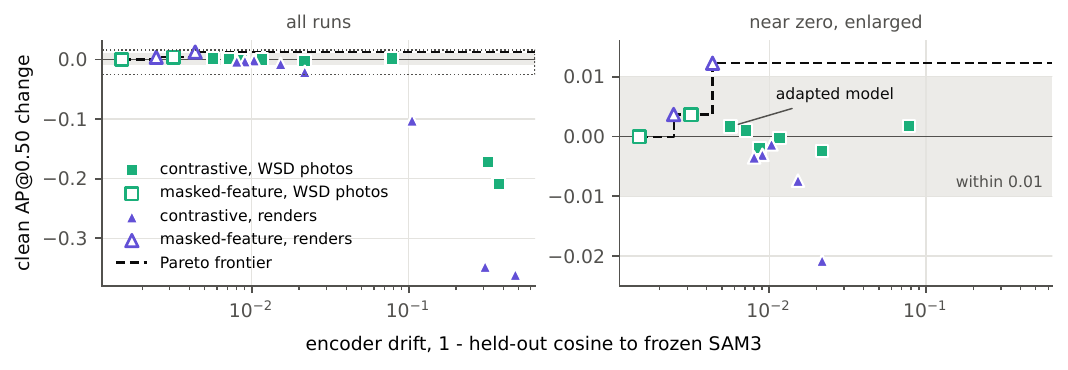}
\caption{Clean validation AP@0.50 change from frozen SAM3 against encoder drift (one minus held-out token cosine) for every seed-0 run of the learning-rate and anchor-weight sweep, contrastive (filled) and masked-feature (hollow). The right panel enlarges the region near zero, and the band is $\pm$0.01. The dashed Pareto frontier (lower drift, higher clean AP) passes only through masked-feature runs, the negative control.}
\label{fig:drift}
\end{figure}

Three exploratory results clarify what the adaptation changes. In an underexposure test, none of the three seeds met the criterion we set in advance, a drop gain above 0.01 at two stops of underexposure both with and without added sensor noise. The three-seed drop gains are 0.008 [0.002, 0.013] without noise and 0.012 [0.002, 0.020] with it. Frozen SAM3 loses only 0.014 AP at two stops, against 0.126 under the 90 degree shadow on validation, so this test left little accuracy to recover and says little about low-light robustness. Untuned contrast-limited adaptive histogram equalization (CLAHE)~\cite{zuiderveld1994clahe}, gamma correction with 0.5, and histogram equalization in front of frozen SAM3 all fall more than 0.01 AP short of the adaptation on dark60, dark90, and the 60 and 90 degree validation renders, and CLAHE in front of the adapted model adds less than 0.01 AP on dark60 and dark90, from one seed and without intervals. As the encoder drifts from the released weights, clean AP of the contrastive runs stays within 0.01 of frozen down to a token cosine of 0.922 for runs trained on WSD photos and 0.985 for runs trained on renders, with one seed per point (Fig.~\ref{fig:drift}).

\subsection{Shadow robustness, confirmatory test}
\label{sec:shadowtest}

\begin{figure}[hbt!]
\centering
\includegraphics[width=\textwidth]{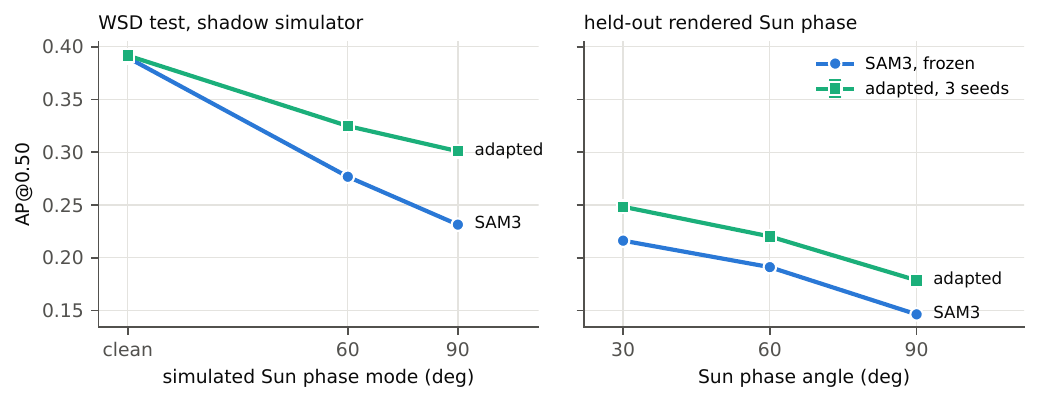}
\caption{AP@0.50 of frozen SAM3 and the label-free adapted model (three-seed mean, bars span the seeds) on WSD test photos with simulated 60 and 90 degree shadow (left) and on held-out renders by Sun phase (right).}
\label{fig:shadow}
\end{figure}

The shadow test was run once, with a success criterion fixed before any adapted model was scored on the test set (Section~\ref{sec:rules}). The endpoint is the drop gain of the adapted model over frozen SAM3, averaged over three seeds, with a paired bootstrap over source photos. The criterion was met (Table~\ref{tab:confirm} and Fig.~\ref{fig:shadow}). The drop gain is 0.046 [0.025, 0.067] at T60 and 0.068 [0.044, 0.093] at T90, and clean accuracy is unchanged, with a difference of $+0.002$ [$-0.002$, $+0.005$] on T0. Frozen SAM3 loses 0.158 AP to the heavier shadow, and the adapted model loses 0.091. By class at T90, the drop gain is 0.222 for bodies and 0.082 for solar arrays, but $-0.017$ for antennas and $-0.016$ for thrusters.

\begin{table}[hbt!]
\caption{\label{tab:confirm}AP@0.50 of frozen SAM3 and the adapted model in the confirmatory shadow test, on WSD test photos without shadow (T0) and with simulated 60 and 90 degree shadow (T60, T90), and on held-out renders at 30, 60, and 90 degree Sun phase (P30, P60, P90). A positive drop gain means the adapted model loses less to shadow.}
\centering
\small
\setlength{\tabcolsep}{4pt}
\sbox{\tabbox}{\begin{tabular}{lcccccc}
\hline
 & T0 & T60 & T90 & P30\textsuperscript{a} & P60 & P90\\
\hline
SAM3, frozen & \nConfFrozenTZero & \nConfFrozenTSixty & \nConfFrozenTNinety & \nConfFrozenPThirty & \nConfFrozenPSixty & \nConfFrozenPNinety\\
adapted\textsuperscript{b} & \nConfAdaptedTZero & \nConfAdaptedTSixty & \nConfAdaptedTNinety & \nConfAdaptedPThirty & \nConfAdaptedPSixty & \nConfAdaptedPNinety\\
\hline
drop gain\textsuperscript{c} & & \nConfGainTSixty & \nConfGainTNinety & & \nConfPhaseGainSixty & \nConfPhaseGainNinety\\
 & & \nConfGainTSixtyCI & \nConfGainTNinetyCI & & \nConfPhaseGainSixtyCI & \nConfPhaseGainNinetyCI\\
\hline
\end{tabular}}%
\usebox{\tabbox}\par\vspace{3pt}
\parbox{\wd\tabbox}{\footnotesize\raggedright
\textsuperscript{a}The success criterion uses T0, T60, and T90. The P columns are secondary.\par
\textsuperscript{b}Label-free encoder adaptation, mean over three seeds.\par
\textsuperscript{c}Drop of frozen SAM3 minus drop of the adapted model, from T0 on photos and from P30 on renders. Brackets are 95\% intervals from a paired bootstrap over source photos (T60, T90) or spacecraft (P60, P90).}
\end{table}

On the held-out rendered Sun phase set, with spacecraft the adapted model never saw, the adapted model gains 0.032, 0.029, and 0.032 AP at P30, P60, and P90, but the drop gain, measured from P30 on renders, is $-0.003$ at P60 and 0.000 at P90. On renders, the adapted model is therefore better at every phase but does not lose less to shadow. Two secondary results help interpret the test. The contrastive model with an anchor weight of 1 has drop gains of 0.044 [0.025, 0.063] at T60 and 0.046 [0.027, 0.066] at T90, but costs 0.011 AP of clean accuracy [$-0.028$, $+0.002$]. Masked-feature adaptation, the negative control, saw the same simulated pairs but loses no less to shadow, with drop gains of $-0.003$ [$-0.008$, $+0.003$] at T60 and 0.000 [$-0.003$, $+0.005$] at T90, so seeing the simulated pairs is not enough without the contrastive objective.

The main caveat is that the shadowed test sets come from the same simulator, at the same two modes, that made the training pairs of the adapted model, and the same shadow on validation informed which model was taken to test. The test therefore confirms robustness to that simulator on new photos, not to real on-orbit shadow. In a check run after the test, ignoring ground-truth parts that are less than 10\% lit, so that detections on them count neither as hits nor as false positives, lowers the drop gains to 0.026 [0.003, 0.050] at T60 and 0.048 [0.019, 0.079] at T90, and at a 20\% cutoff the T60 interval reaches 0. The planned test result stands, and we read this check as the more cautious estimate. A second check after the test, rescoring the same predictions against ground truth rasterized by pycocotools instead of our own polygon filling, gives 0.387 for frozen SAM3 on T0 and drop gains of 0.043 and 0.069, with the same outcome.

\subsection{Supervised baselines}

Starting from the COCO-pretrained Ultralytics checkpoints~\cite{lin2014coco}, we fine-tune YOLO11~\cite{jocher2024yolo11} segmentation models (n, s, m, l, and x) on the 1433 labeled training images at 640~px for 100 epochs, with three seeds for the n and s models. Test scores use the checkpoint that scored best on validation during training, and validation scores use the last checkpoint, since the best one was chosen on that split. YOLO predictions are kept down to a confidence of 0.001, the Ultralytics setting for evaluation, while SAM3 uses its score threshold of 0.05. The set of models was fixed before evaluation, and predictions are rescored on the same ground truth as SAM3. On test, YOLO11n exceeds frozen SAM3 by 0.055 AP [0.013, 0.095]. The largest model, YOLO11x, exceeds it by 0.071, so model capacity matters little. This gap between YOLO and SAM3 likely reflects the price of having no labels, although the two models also differ in architecture and setup. YOLO saw labels at 640~px, while SAM3 saw none at 1008~px and takes new classes as prompts. On small components the comparison is unsettled, as YOLO11n is 0.032 below SAM3 on test [$-0.085$, $+0.026$] and 0.033 above it on validation. At 1024~px, YOLO11n gains 0.009 [$-0.007$, $+0.025$] over 640~px on validation, and 0.022 on small components.

\subsection{Compression and low-SWaP profiling}

Table~\ref{tab:edge} reports the board measurements. Both input sizes fit in the emulated 4~GB configuration, where the frozen model at 1008~px peaks at 1307~MiB of GPU allocation. With four prompts, a frame takes 1.99~s at 672~px and 4.80~s at 1008~px, at about 10.8~W, or 21.6~J and 51.2~J per frame. The encoder runs once per frame and the decoder runs once per prompt, so each additional prompt adds one decoder pass of 174~ms at 672~px and 409~ms at 1008~px. With four prompts this is 35\% of the frame at 672~px, and encoder pruning does not reduce it. On the same board, YOLO11n takes 57~ms and 0.52~J per frame. Reducing the input from 1008 to 672~px costs 0.011 to 0.019 AP on clean validation images and 0.025 to 0.029 on dark90 across the frozen, adapted, and pruned models, and 0.021 to 0.028 on small components in clean images.

\begin{table}[hbt!]
\caption{\label{tab:edge}Cost on a Jetson AGX Orin emulating an Orin Nano 4GB (10~W mode, FP16, batch size 1) and AP@0.50 on the WSD validation split, clean and with simulated 90 degree shadow (dark90).}
\centering
\small
\setlength{\tabcolsep}{4pt}
\sbox{\tabbox}{\begin{tabular}{llccccccc}
\hline
Input & Model & AP clean\textsuperscript{a} & AP dark90\textsuperscript{a} & Params (M) & Encoder (ms)\textsuperscript{b} & Frame (s) & Energy (J)\textsuperscript{c} & Peak (MiB)\textsuperscript{d}\\
\hline
672 px & SAM3, frozen & \nEdgeFrozenMidAPClean & \nEdgeFrozenMidAPDarkNinety & \nEdgeFrozenMidParams & \nEdgeFrozenMidEnc & \nEdgeFrozenMidFrame & \nEdgeFrozenMidEnergy & \nEdgeFrozenMidPeak\\
 & adapted & \nEdgeAdaptedMidAPClean & \nEdgeAdaptedMidAPDarkNinety & \multicolumn{5}{c}{\textit{same architecture and cost as frozen}}\\
 & adapted, pruned\textsuperscript{e} & \nEdgePrunedMidAPClean & \nEdgePrunedMidAPDarkNinety & \nEdgePrunedMidParams & \nEdgePrunedMidEnc & \nEdgePrunedMidFrame & \nEdgePrunedMidEnergy & \nEdgePrunedMidPeak\\
\hline
1008 px & SAM3, frozen & \nEdgeFrozenFullAPClean & \nEdgeFrozenFullAPDarkNinety & \nEdgeFrozenFullParams & \nEdgeFrozenFullEnc & \nEdgeFrozenFullFrame & \nEdgeFrozenFullEnergy & \nEdgeFrozenFullPeak\\
 & adapted & \nEdgeAdaptedFullAPClean & \nEdgeAdaptedFullAPDarkNinety & \multicolumn{5}{c}{\textit{same architecture and cost as frozen}}\\
 & adapted, pruned\textsuperscript{e} & \nEdgePrunedFullAPClean & \nEdgePrunedFullAPDarkNinety & \nEdgePrunedFullParams & \nEdgePrunedFullEnc & \nEdgePrunedFullFrame & \nEdgePrunedFullEnergy & \nEdgePrunedFullPeak\\
\hline
640 px & YOLO11n-seg\textsuperscript{f} & \nEdgeYoloNanoAP & & \nEdgeYoloNanoParams & & \nEdgeYoloNanoFrameS & \nEdgeYoloNanoEnergy & \nEdgeYoloNanoPeak\\
 & YOLO11s-seg\textsuperscript{f} & \nEdgeYoloSmallAP & & \nEdgeYoloSmallParams & & \nEdgeYoloSmallFrameS & \nEdgeYoloSmallEnergy & \nEdgeYoloSmallPeak\\
1024 px & YOLO11n-seg\textsuperscript{f} & \nEdgeYoloWideAP & & \nEdgeYoloWideParams & & \nEdgeYoloWideFrameS & \nEdgeYoloWideEnergy & \nEdgeYoloWidePeak\\
\hline
\end{tabular}}%
\usebox{\tabbox}\par\vspace{3pt}
\parbox{\wd\tabbox}{\footnotesize\raggedright
\textsuperscript{a}Scored off the board, on the GPU cluster in FP16. Adapted and pruned rows are means over three seeds and are exploratory.\par
\textsuperscript{b}Cost columns are means over three board runs for SAM3 and one board run of seed 0 for YOLO11-seg.\par
\textsuperscript{c}Measured on the AGX module rails, so only ratios between models are expected to carry over to an Orin Nano.\par
\textsuperscript{d}Peak allocated GPU memory.\par
\textsuperscript{e}Encoder with 30\% of its MLP channels removed, recovered by label-free distillation.\par
\textsuperscript{f}Fine-tuned on WSD labels from COCO-pretrained weights, scored at the last checkpoint. AP is the mean over three seeds.}
\end{table}

Pruning makes the encoder 12.1\% faster at 1008~px (9.4\% to 16.7\% over run pairs) and 10.0\% faster at 672~px. Per frame, the savings are 9.3\% at 1008~px and 5.8\% at 672~px in time, and 8.3\% and 6.9\% in energy at the same two sizes, and peak memory falls by 13.5\% at 1008~px. These values include three runs whose encoder times varied unusually. The first frozen run at 1008~px was slow for an unknown reason, and the other two are the first and last pruned runs at 672~px. Over the two repeat runs of each model alone, which still include that last pruned run, the same savings are 10.1\% at 672~px and 9.6\% at 1008~px for the encoder, 6.3\% and 6.1\% per frame in time, and 7.6\% and 7.0\% in energy. The pruned encoder needs 17.8\% fewer FLOPs at 672~px and 17.0\% fewer at 1008~px, so the board converts about 57\% of the encoder FLOP saving into time, against 38\% to 42\% when the same encoders are timed on an H200 GPU slice.

Against the unpruned model on validation, the pruned and recovered model differs by $+0.013$ [$+0.005$, $+0.018$] on clean images, $+0.015$ [$+0.008$, $+0.022$] on dark60, and $+0.002$ [$-0.003$, $+0.009$] on dark90, so it shows no measurable accuracy loss. Before recovery, pruning costs 0.038 AP on clean images. The pruned model drops 0.010 [0.002, 0.016] more at dark90 than the unpruned model, but it keeps most of the shadow robustness of the adapted model (Table~\ref{tab:edge}). These results are exploratory and use one configuration, with no sweep and no margin set in advance.

For the adapted model, weight-only INT8 stays within 0.001 AP of FP16 on the clean, dark60, and dark90 validation sets at both sizes. On the board, it cuts the weights from 929 to 506~MiB and peak allocated memory by 36\% at 672~px and 32\% at 1008~px. It does not save time. The encoder is 12.9\% slower at 672~px (6.9\% to 19.7\% over run pairs) and 3.9\% slower at 1008~px (0.0\% to 8.2\% over run pairs), and energy per frame rises by 7.7\% and 3.7\%. Three of the FP16 runs in the INT8 comparison had unusually variable encoder times. FP16 is within 0.01 AP of bfloat16 and closer to FP32 (score cosine 0.9998 against 0.979), so it is the board precision, and there its scores match FP32 with cosine 0.990 at 672~px and 0.997 at 1008~px. All board measurements come from one emulated board.

Table~\ref{tab:spark} gives the same measurements on the GB10 system. A frame of frozen SAM3 takes \nGbFrozenMidFrameMs~ms at 672~px and \nGbFrozenFullFrameMs~ms at 1008~px, \nGbFrozenMidSpeed{} and \nGbFrozenFullSpeed{} times faster than on the emulated Orin Nano, with scores that match FP32 at a cosine of \nGbCosMin, and YOLO11n takes \nGbYoloFrameMs~ms. Pruning saves \nGbEncSaveFull\% of encoder time at both sizes, far more than its FLOP saving. Timed on its own on this GPU and software stack, the second MLP layer of the unpruned encoder, with 4736 inputs, runs five to six times slower per FLOP than the pruned one, so a better-tuned kernel would likely speed up the frozen model as well. The GB10's GPU alone draws \nGbFrozenFullPower~W at 1008~px, several times the whole emulated module, so the system itself is not a flight computer. At 672~px, though, it runs frozen SAM3 at \nGbFrozenMidFps{} and the pruned model at \nGbPrunedMidFps{} frames per second, and as hardware efficiency keeps improving, a next generation of onboard computers could in principle deliver these rates at a much lower energy cost.

\begin{table}[hbt!]
\caption{\label{tab:spark}Cost of the edge exports in Table~\ref{tab:edge} on a Dell Pro Max with GB10 (FP16, batch size 1, prompts post-processed together), with the same images, prompts, and frame counts.}
\centering
\small
\setlength{\tabcolsep}{4pt}
\sbox{\tabbox}{\begin{tabular}{llccccccc}
\hline
Input & Model & Encoder (ms)\textsuperscript{a} & Frame (ms) & Frames/s & Speedup\textsuperscript{b} & GPU power (W)\textsuperscript{c} & Energy (J)\textsuperscript{c} & Peak (MiB)\\
\hline
672 px & SAM3, frozen & \nGbFrozenMidEnc & \nGbFrozenMidFrameMs & \nGbFrozenMidFps & \nGbFrozenMidSpeed & \nGbFrozenMidPower & \nGbFrozenMidEnergy & \nGbFrozenMidPeak\\
 & adapted, pruned & \nGbPrunedMidEnc & \nGbPrunedMidFrameMs & \nGbPrunedMidFps & \nGbPrunedMidSpeed & \nGbPrunedMidPower & \nGbPrunedMidEnergy & \nGbPrunedMidPeak\\
1008 px & SAM3, frozen & \nGbFrozenFullEnc & \nGbFrozenFullFrameMs & \nGbFrozenFullFps & \nGbFrozenFullSpeed & \nGbFrozenFullPower & \nGbFrozenFullEnergy & \nGbFrozenFullPeak\\
 & adapted, pruned & \nGbPrunedFullEnc & \nGbPrunedFullFrameMs & \nGbPrunedFullFps & \nGbPrunedFullSpeed & \nGbPrunedFullPower & \nGbPrunedFullEnergy & \nGbPrunedFullPeak\\
640 px & YOLO11n-seg & & \nGbYoloFrameMs & \nGbYoloFps & \nGbYoloSpeed & \nGbYoloPower & \nGbYoloEnergy & \nGbYoloPeak\\
\hline
\end{tabular}}%
\usebox{\tabbox}\par\vspace{3pt}
\parbox{\wd\tabbox}{\footnotesize\raggedright
\textsuperscript{a}Means over two runs for SAM3 and one run of seed 0 for YOLO11n-seg.\par
\textsuperscript{b}Frame time on the emulated Orin Nano in Table~\ref{tab:edge} divided by frame time here.\par
\textsuperscript{c}GPU only, from \texttt{nvidia-smi}, so not comparable with the module power and energy in Table~\ref{tab:edge}.}
\end{table}

\section{Discussion}
\label{sec:discussion}

Promptable models let an inspection system take new component targets as text after launch, without retraining, revalidating, or uploading new weights. Promptability does not make perception uniformly reliable, though. Antennas and thrusters may be small, occluded, low contrast, or similar to the hardware around them, so aggregate metrics can hide failures on the parts that often matter most for inspection. Prompt wording is also part of the system, since structured prompts that describe geometry beat bare category names on three of the four classes.

Two results go beyond prompting. Label-free adaptation before launch adds robustness to simulated shadow at no inference cost, confirmed on test for shadow from the simulator used in training. In exploratory validation runs, pruning makes the encoder about 10\% faster with no measurable accuracy loss, and INT8 nearly halves the weight memory but slows the encoder, all on an AGX Orin emulating a 4~GB module in the 10~W mode. These address the lighting and onboard-cost questions left open in~\cite{welsh2026postlaunch}. By class at T90 the shadow gain comes mostly from the body, and it shrinks as more dark parts are ignored, which suggests that the model partly learns our simulator. On cost, INT8 kernels through TensorRT are the natural next step, and because the decoder runs once per prompt, the number of prompts is a deployment parameter in its own right.

The supervised baseline shows the other side of the tradeoff. YOLO11n is more accurate in distribution and far cheaper on the board, but it is closed-vocabulary and needs labels for every new class, so a practical system might pair a small fixed detector for recurring targets with a promptable model for targets that appear after launch.

Training, validation, and testing use shadow from a single simulator, and the evaluation includes no real on-orbit test imagery (Section~\ref{sec:shadowtest}). The simulated shadows retain faint texture inside dark parts, where the renders are fully black, which may explain why the drop gain vanishes on renders and shrinks when dark parts are ignored. The test split is small (129 images), class and size are confounded, and each prompt family is represented by a single wording. SAM3's training data may include the web photos in WSD, and we did not evaluate a distilled-student baseline. Hardware measurements come from a single AGX Orin emulating an Orin Nano 4GB and a single GB10 system. Because we measured energy on the AGX module rails, the absolute values describe that module, and only ratios between models are likely to carry over. Inference uses PyTorch in eager mode rather than TensorRT, and the first frozen run at 1008~px was slow for an unknown reason. The pruning and INT8 results are exploratory because each was evaluated in a single configuration on the validation set only, and we did not prespecify an accuracy margin for pruning.

\section{Conclusion}
\label{sec:conclusion}

We presented a deployment-oriented study of promptable vision--language models for spacecraft inspection. Frozen SAM3 with text prompts serves as the post-launch interface, so new targets are specified through prompts without retraining or uploading new weights. Label-free adaptation of the image encoder before launch adds robustness to simulated shadow at no inference cost and without changing clean accuracy, confirmed on test for shadow from the same simulator used in training. In exploratory validation runs, pruning reduces encoder time with no measurable accuracy loss, and weight-only INT8 quantization reduces memory but makes the encoder slower. On a Jetson AGX Orin emulating an Orin Nano 4GB in the 10~W mode, a frame takes about 2~s at 672~px and 4.8~s at 1008~px, and both input sizes fit in the emulated 4~GB of memory. That leaves a wide gap to a fixed detector, since frozen SAM3 at 1008~px takes \nGbYoloGapFrozenBoard{} times as long as YOLO11n-seg on the same module. The smaller input and pruning narrow it to \nGbYoloGapBoard{} times, and larger edge hardware shortens every frame further. On a Dell Pro Max with GB10, the pruned model at 672~px runs at \nGbPrunedMidFps{} frames per second, \nGbBridgeTotal{} times faster than the frozen model at 1008~px on the small module. That system draws several times the module's power and is not flight hardware today, but as edge compute grows and models become more efficient, onboard promptable inspection is closer than the small-module numbers alone suggest. Promptable VLMs are most useful for flexible target specification, while smaller fixed models remain more accurate in distribution and far cheaper for recurring inspection tasks. Future work includes real on-orbit imagery, INT8 kernels through TensorRT, a comparison against a distilled student, and paraphrase sets for each prompt family.

\section*{Acknowledgments}

The authors gratefully acknowledge Dell Technologies, and in particular the Dell Pro Precision division, for providing a Dell Pro Max with GB10 and a Dell Pro Max T2 workstation equipped with an Intel Core Ultra 9 285K processor, 128 GB of DDR5 ECC memory, and NVIDIA RTX PRO 6000 Blackwell GPU, which supported this work. The views and conclusions expressed herein are solely those of the authors and do not necessarily reflect those of Dell Technologies.

The authors also acknowledge the National Institute of Standards and Technology (NIST) support of Florida Tech's AI.Panther HPC/GPU cluster used in this study. %

The authors used Claude Opus 5.5 to assist with developing the software and revising the manuscript.

\bibliography{references}

\end{document}